%% file: main.tex
\documentclass[10pt,twocolumn,letterpaper]{article}

\ifdefined\pdfsuppressptexinfo
\fi

\usepackage[pagenumbers]{cvpr}      

\input{preamble}
\providecommand{\nolinenumbers}{}

\definecolor{cvprblue}{rgb}{0.21,0.49,0.74}
\usepackage[pagebackref,breaklinks,colorlinks,allcolors=cvprblue,hypertexnames=false]{hyperref}
\hypersetup{
  pdftitle={CABLE: Calibrating Cascaded Binary Verification for Zero-Shot Image Classification},
  pdfauthor={Tianrui Wang, Pei Ke, Ziyi Wang, Kerui Tao, Bing Su, Haipeng Li, Bing Zeng}
}

\def\confName{CVPR}
\def\confYear{2027}

\title{CABLE: Calibrating Cascaded Binary Verification for Zero-Shot Image Classification}

\author{
Tianrui Wang\textsuperscript{1}, Pei Ke\textsuperscript{1},
Ziyi Wang\textsuperscript{2}, Kerui Tao\textsuperscript{3},\\
Bing Su\textsuperscript{3}, Haipeng Li\textsuperscript{4}, Bing Zeng\textsuperscript{1}\\
{\normalsize\textsuperscript{1}University of Electronic Science and Technology of China}\\
{\normalsize\textsuperscript{2}Zhejiang University}\\
{\normalsize\textsuperscript{3}Beijing Jiigan Technology Co., Ltd.}\\
{\normalsize\textsuperscript{4}The Hong Kong University of Science and Technology}
}

\begin{document}
\raggedbottom
\twocolumn[{%
  \maketitle
  \noindent\makebox[\textwidth][c]{%
    \begin{minipage}{0.94\textwidth}
      \input{sec/0_abstract}
    \end{minipage}%
  }\par
  \begin{minipage}{\textwidth}
    \centering
    \includegraphics[width=0.89\linewidth,trim={0bp 24bp 0bp 0bp},clip]{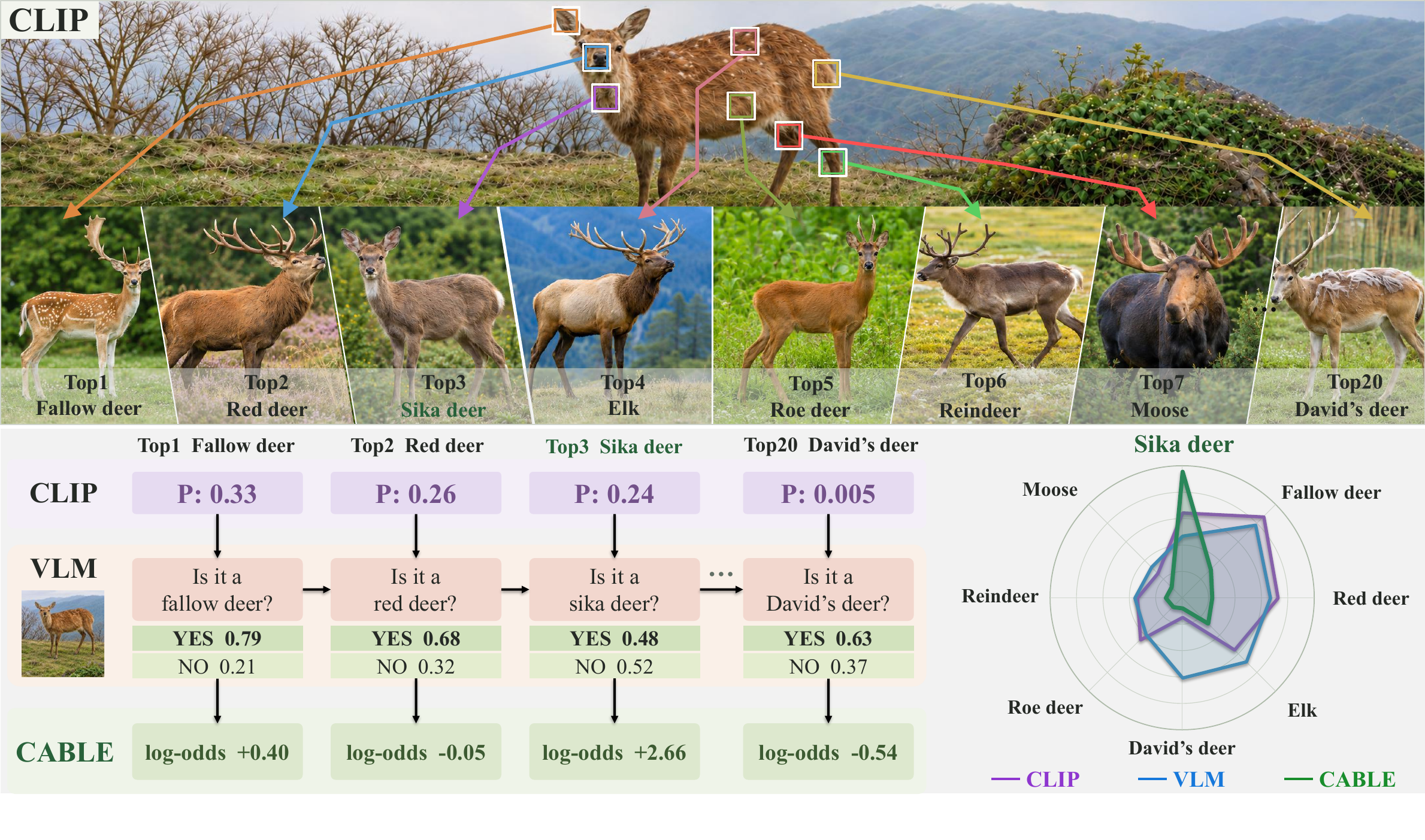}
    \captionof{figure}{A classification example of CABLE: calibration corrects CLIP's top-1 prediction (Fallow deer) to Sika deer.}
    \label{fig:teaser}
  \end{minipage}
  \par\vspace{\intextsep}
}]
\input{sec/1_intro}
\input{sec/2_relatedWork}
\input{sec/3_methods}
\input{sec/4_experiments}

\input{sec/5_conclusion}
\input{sec/llm_usage}
\input{sec/appendix}

{
    \small
    \bibliographystyle{ieeenat_fullname}
    \bibliography{main}
}

\end{document}

%% file: preamble.tex
\usepackage[T1]{fontenc}
\usepackage{multirow}
\usepackage{tabularx}
\usepackage{colortbl}
\usepackage{float}
\usepackage{stfloats}
\usepackage{placeins}

\DeclareMathOperator*{\argmax}{arg\,max}



%% file: sec/0_abstract.tex
\begin{abstract}
Zero-shot image classification aims to recognize the category label of images
without task-specific labeled data. Most of the existing methods directly select
the correct category from a large label space, which remains challenging
particularly when candidate categories are semantically similar. Even strong
vision-language models (VLMs) are prone to inter-class confusion. While some
recent methods tend to decompose multi-category classification into per-candidate
binary verification, the YES/NO logits elicited by independent queries do not
share a common probability space across categories, hindering reliable score
aggregation and final classification. To address this challenge, we introduce
CABLE, a simple yet effective framework that utilizes calibrated cascaded binary
verification without additional model training. This framework first adopts CLIP
to narrow the candidate categories, and then queries a VLM to verify each
candidate in a cascaded manner, yielding YES and NO probabilities for every
category-specific binary decision. Then, CABLE fits category-wise calibration
curves to the cascade outputs and adjusts verification probabilities relative to
category-specific baselines, thereby aligning scores across binary
classification tasks. The calibrated scores are subsequently fused with CLIP
matching probabilities to determine the final classification result. Experiments
across multiple datasets demonstrate that CABLE achieves higher mean classification accuracy than the compared
zero-shot methods and generalizes
across visual domains and model combinations.
\end{abstract}

%% file: sec/1_intro.tex
\section{Introduction}
\label{sec:intro}

Zero-shot image classification directly recognizes the class of images
based on 
class names,
attributes, or natural language descriptions, without training on labeled
examples of the target classes
~\cite{xian2017zeroshot,radford2021learning}. This allows visual models to recognize new classes and reduces the annotation and
training costs of extending the class vocabulary. Compared with models
trained on labeled data,
zero-shot recognition depends more on the coverage of relevant concepts in the pretraining data and the frequency of class names in the pretraining corpus~\cite{udandarao2024no,parashar2024neglected}. Recent advances in generative
vision-language models (VLMs) have improved zero-shot recognition performance~\cite{bai2025qwen3vl,wang2025internvl35}. These models
can predict image classes from visual content and language instructions without
updating their parameters for new classification tasks.
Researchers therefore use VLMs to extract visual attributes, optimize
description prompts, or compare image and class descriptions, providing
additional discriminative information for zero-shot
recognition~\cite{hong2025unlabeled,yang2026endowing}.

Despite these advances, we argue that the core challenge of zero-shot image classification is to select the correct class within a large candidate space, where many classes share similar attributes. This makes it difficult even for strong VLMs to directly distinguish the subtle details that determine class membership. Thus, one line of work screens the candidate set to guide class prediction of VLMs~\cite{wei2024cascade,hao2026g2d}. However, merely
reducing the candidate set does not resolve all confusion between visually similar classes
\cite{udandarao2024no,yang2026endowing}. Another line of work further decomposes the recognition into individual binary verification tasks, focusing each verification on the local decision boundary between one class and the others \cite{zhang2025evolutionary,hu2026binary}.
However, YES/NO probabilities from different class questions are not necessarily aligned to a common calibration scale and need not be directly comparable across candidates~\cite{zadrozny2002transforming,ding2025lvlms}. 

To address these limitations, we propose CABLE, a simple yet effective framework that utilizes calibrated cascaded binary verification without additional model training. This framework first
retains candidates that closely match the
image with CLIP, narrowing the verification scope. To mitigate confusion when choosing among similar candidates, a VLM verifies each candidate in sequence using the original image and dialogue history, yielding YES and NO probabilities for each binary decision.
Since YES/NO probabilities from different class questions lack a common
calibration scale, they are difficult to aggregate reliably for final
classification results. We therefore propose a class-wise binary calibration strategy 
that estimates the selection probability associated with each verification score and adjusts the verification result relative to the class's baseline selection tendency~\cite{firth1993bias,kosmidis2021jeffreys}. Since CLIP
provides both candidate classes and image-text matching information, we combine the calibrated verification results with CLIP matching probabilities to determine the final classification result. This strategy reduces the influence of class confusion and
answer preferences on the final choice among candidate classes.

We evaluate CABLE on eight benchmarks covering multiple visual recognition tasks and further examine its performance with different pretrained model combinations. The experimental results show that CABLE achieves higher mean classification accuracy than the
best zero-shot baseline and generalizes across visual domains and model combinations. 

Our contributions are mainly as follows:
\begin{itemize}
  \item We propose CABLE, a zero-shot image classification framework based on calibrated cascaded binary verification without additional model training.
  \item We design class-wise calibration from the outputs of cascaded binary classification, using class baselines to adjust verification results and reduce the influence of class confusion on final classification results.
  \item Extensive experiments on eight mainstream benchmarks and multiple model combinations demonstrate higher mean classification accuracy than the best baseline and generalization across visual domains and model combinations.
\end{itemize}

%% file: sec/2_relatedWork.tex
\section{Related Work}
\label{sec:related-work}

\subsection{Zero-Shot Image Classification}

Early zero-shot image classification used visual attributes shared across
classes to recognize unseen classes. Lampert et
al.~\cite{lampert2009learning} learned attribute classifiers from seen classes,
then matched the predicted attributes of a test image to the attribute
descriptions of unseen classes. Subsequent methods represented classes with
attribute vectors or word embeddings and learned compatibility between image
and class representations, allowing unseen classes to be ranked during
classification~\cite{akata2013label,frome2013devise}. Other approaches used
semantic relations between classes to construct classifiers for unseen
classes~\cite{changpinyo2016synthesized}, or synthesized visual features from
class descriptions and trained classifiers on those
features~\cite{xian2018feature}. With the development of image--text pretraining,
CLIP enabled zero-shot classification through the similarity between images and
class texts~\cite{radford2021learning}. Subsequent work uses unlabeled test images to adapt prediction caches
or correct class bias~\cite{karmanov2024efficient,zhu2024frolic}. Our work aims to improve zero-shot image classification accuracy by
decomposing multiclass recognition into binary decisions and calibrating the
cascaded binary outputs for each candidate class.

\subsection{Vision-Language Models}

BLIP~\cite{li2022blip} trains image and text encoders together with a text
decoder for image captioning. CoCa~\cite{yu2022coca} combines contrastive
learning with caption generation in an encoder--decoder model.
With the development of pretrained
language models, cross-attention, query Transformers, and linear projections
have been used to pass visual features to language
models~\cite{alayrac2022flamingo,li2023blip2,liu2023visualinstruction}.
Instruction tuning on images, questions, and answers further enables models to
examine specific image content in response to a
question~\cite{liu2023visualinstruction,dai2023instructblip}. Subsequent work
improves how visual information is represented and processed. NVILA increases
input resolution and compresses visual tokens to retain detail while improving
efficiency~\cite{liu2025nvila}. Qwen3-VL integrates features from different
layers of the visual encoder to strengthen vision-language
alignment~\cite{bai2025qwen3vl}. These advances support more detailed visual question answering
and reasoning~\cite{bai2025qwen3vl,wang2025internvl35}. We use VLMs for zero-shot binary classification and examine class
confusion and semantic preferences in these decisions.

\begin{figure*}[!t]
  \centering
  \includegraphics[width=\textwidth,trim={7.83bp 40.73bp 72.04bp 27.63bp},clip]{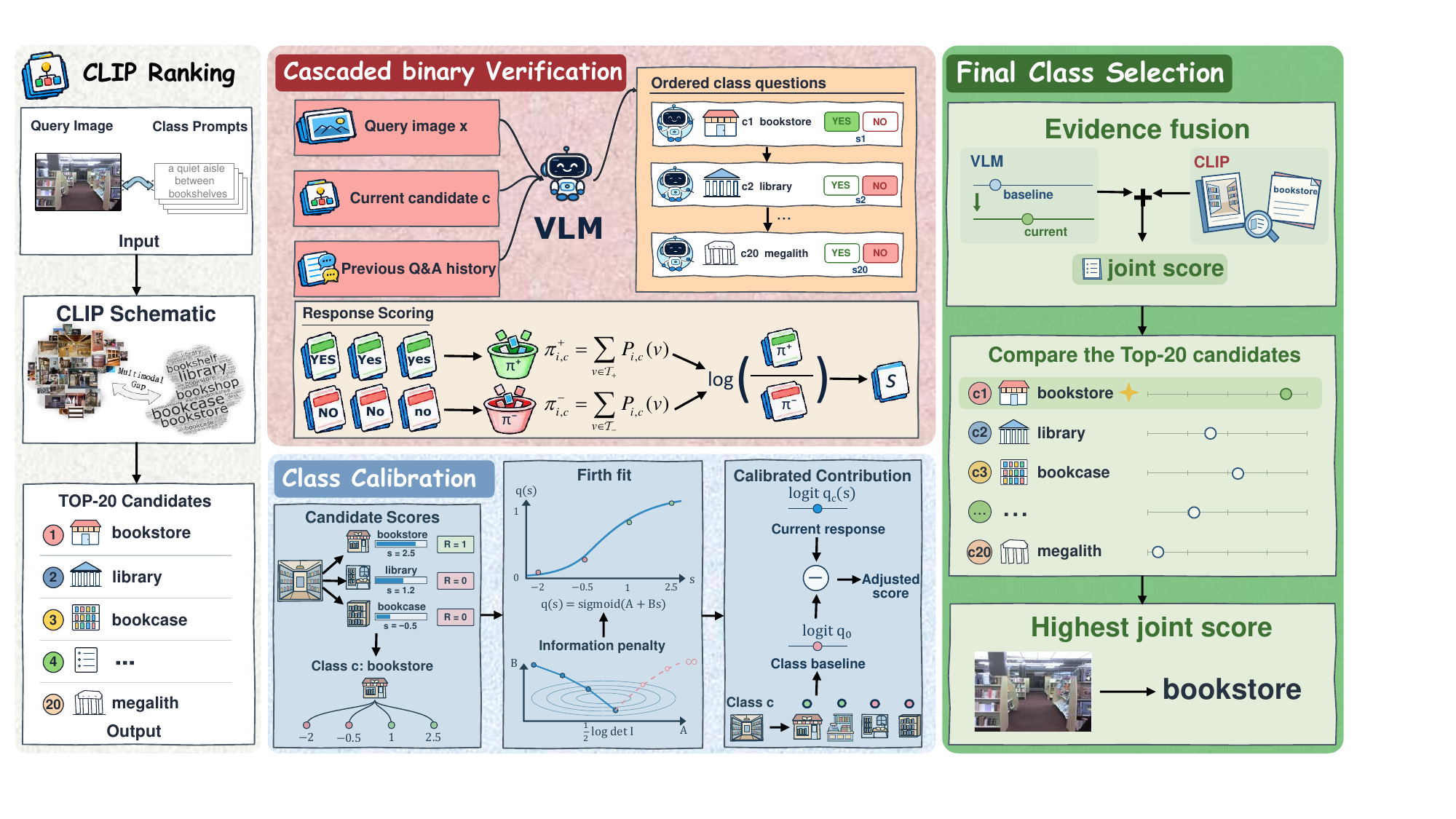}
  \caption{Classification pipeline of CABLE. CLIP retains the $K$ classes
  with the highest image--text matching probabilities. The VLM verifies
  each candidate using the original image and preceding questions and
  answers, taking the log ratio of YES to NO probabilities as the
  verification score. From zero-shot cascade outputs, we record each
  image's candidate with the highest original verification score and
  fit a selection probability for each class using Firth logistic
  regression. Finally, we add the change in selection log odds relative
  to the class baseline to the CLIP log probability and predict the
  candidate with the highest resulting score.}
  \label{fig:pipeline}
\end{figure*}

\subsection{Model Calibration}

Post-hoc calibration typically uses a labeled calibration set to fit a mapping
from model outputs to predicted probabilities. Common methods include sigmoid
fitting~\cite{platt2000probabilistic}, isotonic
regression~\cite{zadrozny2002transforming}, and temperature
scaling~\cite{guo2017calibration}. For multiclass predictions, Kull et
al.~\cite{kull2019beyond} use Dirichlet calibration to jointly transform the
predicted class probabilities. Under unlabeled conditions, calibration has also
been incorporated into test-time prompt tuning by increasing the dispersion of
class text features~\cite{yoon2024ctpt} or imposing orthogonality constraints on
those features~\cite{sharifdeen2025otpt}. Related work on language models uses
content-free inputs~\cite{zhao2021calibrate} or unlabeled test
batches~\cite{zhou2024batch} to estimate answer preferences and adjust the
prediction distribution. In this work, we propose category-wise calibration of cascaded binary verification for zero-shot image classification to account for answer preferences associated with different category names and dialogue histories.

%% file: sec/3_methods.tex
\section{Method}
\label{sec:method}

\subsection{Overview}
\label{sec:overview}

Given an unlabeled image batch $\mathcal{X}=\{x_i\}_{i=1}^{N}$
and a class vocabulary $\mathcal{Y}$, CABLE predicts a class
$\widehat y_i\in\mathcal{Y}$ for each image $x_i\in\mathcal{X}$.
Figure~\ref{fig:pipeline} shows the zero-shot classification
pipeline of CABLE. CLIP first retrieves candidate
classes, restricting classification to these candidate classes. The
VLM then uses the original image and preceding question--answer
pairs to verify each candidate through successive YES/NO questions,
decomposing multi-class selection into judgments about individual
classes. However, class names and dialogue contexts can
affect answer preferences, making verification scores difficult
to compare across turns. We therefore use the unlabeled outputs
of the cascade to fit class-wise probability mappings
and adjust the verification results relative
to each class's baseline selection tendency. Finally, the
calibrated scores are combined with CLIP image--text matching
probabilities, bringing the two sources of evidence together to
determine the final class prediction from the candidate list.

\subsection{Cascaded Binary Verification}
\label{sec:verification}

CLIP~\cite{radford2021learning} assigns a matching
probability $p_{i,c}$ to each class $c\in\mathcal{Y}$.
Direct selection from a large class vocabulary can increase confusion among competing categories
\cite{hao2026g2d}. When CLIP's first prediction is incorrect,
the true class can still appear among its leading alternatives.
Candidate coverage and the number of classes to verify must
therefore be considered together, rather than retaining only
the first prediction. Following the candidate budget used by
SCAN~\cite{yang2026endowing}, we retain the $K=20$ classes with
the highest probabilities, or all classes when fewer are
available. For each image, the resulting list is ordered by descending
CLIP probability and denoted by $\mathcal{C}_i$.

To reduce interference from comparing several similar classes
at once, we decompose multi-class recognition into binary
judgments. Each question asks whether the image belongs to the
current candidate class and requests a YES/NO answer. This avoids
requiring the VLM to distinguish all candidate names
simultaneously. We keep the verification sequence in one
dialogue, introducing the original image in the first turn
and retaining each question--answer pair as context for
subsequent candidates. Prompt templates and dialogue
construction are given in Appendix~\ref{sec:prompt-templates}.

For each question, we read the next-token probability
$P_{i,c}(v)$ at the first answer position. Let
$\mathcal{T}_{+}$ contain the single-token variants of YES,
Yes, and yes, with and without a leading space, and let
$\mathcal{T}_{-}$ contain the corresponding NO variants.
The affirmative and negative answer probabilities are
\begin{equation}
\label{eq:answer-probabilities}
\pi^{+}_{i,c}=\sum_{v\in\mathcal{T}_{+}}P_{i,c}(v),\qquad
\pi^{-}_{i,c}=\sum_{v\in\mathcal{T}_{-}}P_{i,c}(v).
\end{equation}
To measure the model's preference between the two answers, we
consider their probability difference and ratio. A difference depends
on the absolute probability mass assigned to these answers, whereas
the ratio measures their relative support. We therefore use the
ratio and take its logarithm for subsequent calibration:
\begin{equation}
\label{eq:score}
s_{i,c}=\log\frac{\pi^{+}_{i,c}}{\pi^{-}_{i,c}}.
\end{equation}
Its sign indicates whether the model favors affirmation or
rejection, and its magnitude retains the strength of that
preference. In particular, $s=0$ denotes equal support for the
two answers. After each query, we append Yes when $s_{i,c}>0$
and No otherwise. Subsequent questions are conditioned on the
original image and preceding question--answer pairs. The continuous verification log ratios are stored separately for
the final classification over all candidates. Rather than collapsing each image to a single decision, we keep these
per-class scores together with the resulting selection records, which Sec.~\ref{sec:calibration} then uses to account for
each class's own answer preference and make verification scores comparable across classes.


\subsection{Class-wise Binary Calibration}
\label{sec:calibration}

\begin{figure}[!htbp]
  \centering
  \includegraphics[width=\columnwidth,trim={56.68bp 38.26bp 169.91bp 74.90bp},clip]{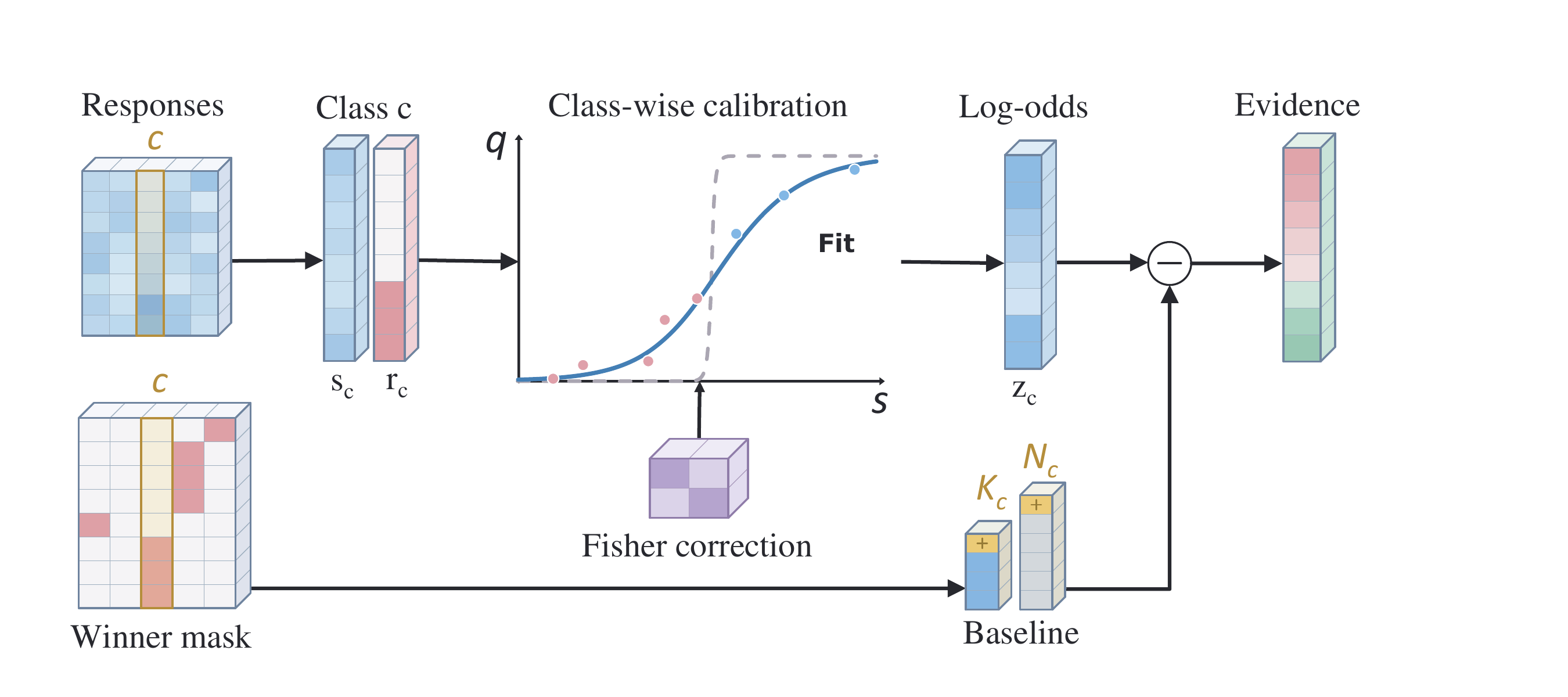}
  \caption{Illustration of class-wise probability calibration. Verification scores and
  within-list selection records are used to estimate a selection
  probability for each class. The fitted probability is converted
  to log odds, and the class baseline log odds are subtracted to
  obtain the calibrated score used with CLIP. The dashed and
  solid curves illustrate ordinary and bias-reduced logistic fits,
  respectively.}
  \label{fig:firth-calibration}
\end{figure}

The binary questions use the same answer vocabulary, but their
verification results are conditioned on different class
names and dialogue histories. The same verification log
ratio can therefore have different meanings for different
classes. The cascade provides both the local verification of
each candidate and its selection relative to other candidates.
To make the results of different binary classification tasks
comparable, we establish an estimable binary probability relationship
between these two outputs. Logistic regression maps each class's
verification results to the same selection event. We estimate
these probability mappings with a bias-reduced likelihood
\cite{firth1993bias,kosmidis2021jeffreys}. This lets us compare the
fitted selection probability with the class's baseline selection
tendency and calibrate the result of each binary task.
Figure~\ref{fig:firth-calibration} illustrates the class-wise
fit and baseline adjustment.

Fitting this binary relationship requires records of selected
and unselected candidates, which can be obtained from the
cascade outputs. We mark the candidate with the largest
original VLM verification log ratio as selected. This event is
determined by the complete verification sequence and gives one
selected record per image:
\begin{equation}
\label{eq:target}
R_{i,c}=\mathbf{1}\!\left\{
c=\argmax_{d\in\mathcal{C}_i}s_{i,d}\right\}.
\end{equation}
Thus, the candidate with the largest original verification
log ratio receives $R_{i,c}=1$, and all other candidates receive
$R_{i,c}=0$. Ties are resolved by CLIP candidate order. For
class $c$, we collect paired records $(s_{i,c},R_{i,c})$ from
the image set $\mathcal{D}_c=\{i:c\in\mathcal{C}_i\}$. Let
$N_c=|\mathcal{D}_c|$ be the number of times the class is
queried and $K_c=\sum_{i\in\mathcal{D}_c}R_{i,c}$ the number
of times it is selected. These records describe the VLM's
selection among the candidates, rather than whether a candidate
is the ground-truth class. We fit the class-wise probability
mappings from these unlabeled records; ground-truth labels are
used only to evaluate the final predictions.

We then use the verification log ratio $s$ for class $c$ to estimate
$q_c(s)$, the probability that the candidate becomes the VLM's
first choice within the candidate list. A larger $s$ indicates a
stronger preference for YES over NO. We fit a sigmoid to relate
this binary verification result to selection probability, estimating
its parameters separately for each class~\cite{platt2000probabilistic,lin2007note}:
\begin{equation}
\label{eq:logistic}
q_c(s)=\frac{1}{1+\exp[-(A_c+B_cs)]}.
\end{equation}
Here $A_c$ adjusts the class-specific offset, and $B_c$
determines how a change in verification log ratio affects
selection probability. This two-parameter model describes the
class selection frequency and its first-order association
with the verification log ratio. Its conditional maximum-entropy
derivation is provided for reference in
Appendix~\ref{sec:sigmoid-derivation}.

Some classes have few selected records, and the verification
log ratio can separate selected from unselected records.
Ordinary logistic regression can then produce divergent
coefficients. We use a bias-reduced
likelihood~\cite{firth1993bias}, which yields finite mapping
parameters under separation when the design matrix has full
rank~\cite{kosmidis2021jeffreys}:
\begin{equation}
\label{eq:firth}
(\widehat A_c,\widehat B_c)=\argmax_{A_c,B_c}
\left[\ell_c+\tfrac12\log\det I_c\right].
\end{equation}
Here $\ell_c$ is the Bernoulli log likelihood of the selection
records, and $I_c$ is the Fisher information matrix of the
two regression coefficients. The information penalty stabilizes
estimation from sparse or separated records. Neither
coefficient is subject to a sign constraint. The full fitting criterion for each candidate class is provided
in Appendix~\ref{sec:firth-baseline}.

To distinguish the current image's verification result from
a class's general tendency to be selected, we also estimate a
class baseline without the current verification log ratio.
Specifically, we set $B_c=0$ for the baseline calculation while
retaining the information penalty of the original two-parameter
model~\cite{firth1993bias}. This gives the baseline selection
probability:
\begin{equation}
\label{eq:null-probability}
q_{0,c}=\frac{K_c+1}{N_c+2}.
\end{equation}
Under the retained two-parameter information penalty, this is
equivalent to adding one effective count to each of the selected
and unselected outcomes~\cite{firth1993bias,kosmidis2021jeffreys}. This keeps the
baseline odds finite even when a class is always or never
selected; the derivation is provided in
Appendix~\ref{sec:firth-baseline}. We adjust the fitted selection probability relative to this
baseline, using log odds to express the calibrated result:
\begin{equation}
\label{eq:increment}
e_{i,c}=\log\frac{q_c(s_{i,c})}{1-q_c(s_{i,c})}
-\log\frac{q_{0,c}}{1-q_{0,c}}.
\end{equation}
Thus, a candidate receives a higher calibrated score when its
current verification result raises the fitted selection
probability above the class baseline, and a lower score when
the probability falls below it. The CLIP candidate probability
measures the match between the image and class name,
while the calibrated verification score measures the VLM's
support relative to the class baseline. To combine these two
sources of evidence, we add the CLIP log probability to the
calibrated verification score:
\begin{equation}
\label{eq:decision}
\begin{aligned}
S_{i,c}&=\log p_{i,c}+e_{i,c},\\
\widehat y_i&=\argmax_{c\in\mathcal{C}_i}S_{i,c}.
\end{aligned}
\end{equation}
Through this process, CABLE applies cascaded binary verification
to every class retained by CLIP, uses calibration to reduce
the influence of answer preferences in the cascade, and combines
the results with image--text matching information to determine
the final class. Figure~\ref{fig:pipeline} summarizes how these steps are combined
to produce the final zero-shot image classification result.

%% file: sec/4_experiments.tex
\FloatBarrier
\section{Experiments}
\label{sec:experiment}

We describe the implementation in Sec.~\ref{sec:implementation},
followed by quantitative and qualitative comparisons in
Secs.~\ref{sec:quantitative} and~\ref{sec:qualitative}.
Section~\ref{sec:model-transfer} examines generalization across
model pairs and visual domains. Sections~\ref{sec:ablation} and
\ref{sec:statistical-comparison} present ablation studies and
statistical comparisons. Dataset splits, text templates, baseline
implementation details, and computational cost are provided in
Appendix~\ref{sec:experimental-details}.

\input{tables/table1}

\subsection{Implementation Details}
\label{sec:implementation}

We use the CLIP preprocessing and candidate budget of
SCAN~\cite{yang2026endowing} and evaluate two model pairs:
CLIP ViT-B/32 with Qwen2.5-VL-7B and CLIP ViT-B/16 with
Qwen2.5-VL-32B~\cite{radford2021learning,bai2025qwen25vl}.
CLIP uses its native 224-pixel input and one text template,
\texttt{a photo of a \{\}.}, for each class. CLIP probabilities
are computed by applying softmax to 100 times the image--text
cosine similarities over the full class vocabulary. It retains
the Top-20 classes, or all classes if fewer are available. VLM inference uses
bfloat16 with processor bounds of 3,136--12,845,056 pixels.
Each retained class is queried in descending CLIP order, preserving
actual YES/NO answers in the dialogue history. The complete question templates and dialogue formats are
specified in Appendix~\ref{sec:prompt-templates}.

All CLIP and VLM parameters remain fixed. Calibration of
the VLM cascade outputs updates only two coefficients per
class. For each class, we collect the cascade verification
records from all images in the current unlabeled query set
whose candidate lists include that class, and fit its
coefficients using Eq.~\ref{eq:firth}.
We use damped Newton updates with a
gradient tolerance of $10^{-7}$ and at most 300 iterations;
the numerical settings are fixed across datasets. ImageNet
verification runs on four NVIDIA GeForce RTX 4090 D GPUs.
The timing scope and hardware details are reported with the
computational cost analysis in Appendix~\ref{sec:cost}.

\subsection{Quantitative Comparison}
\label{sec:quantitative}

To examine CABLE's performance across different visual recognition
tasks, we select eight datasets covering fine-grained recognition,
scene recognition, general object classification, and action
recognition. Table~\ref{tab:main} reports zero-shot classification
accuracy. We compare CABLE with methods that improve CLIP
predictions through test-time adaptation, image--text augmentation,
or class-bias correction~\cite{shu2022test,karmanov2024efficient,menon2023visual,zhu2024frolic},
as well as classification methods that combine CLIP with generative
VLMs~\cite{wei2024cascade,hao2026g2d,yang2026endowing}.

CABLE's accuracy gains over SCAN span fine-grained
recognition, scene recognition, and large-scale object
recognition. With both CLIP ViT-B/32 and ViT-B/16, CABLE
outperforms SCAN on most datasets, improving the mean
accuracy across the eight datasets by 1.33 and 1.23
percentage points, respectively.

\FloatBarrier
\subsection{Qualitative Comparison}
\label{sec:qualitative}

\begin{figure*}[!tbp]
  \centering
  \includegraphics[width=\textwidth,trim={0.59bp 1.56bp 0.00bp 0.86bp},clip]{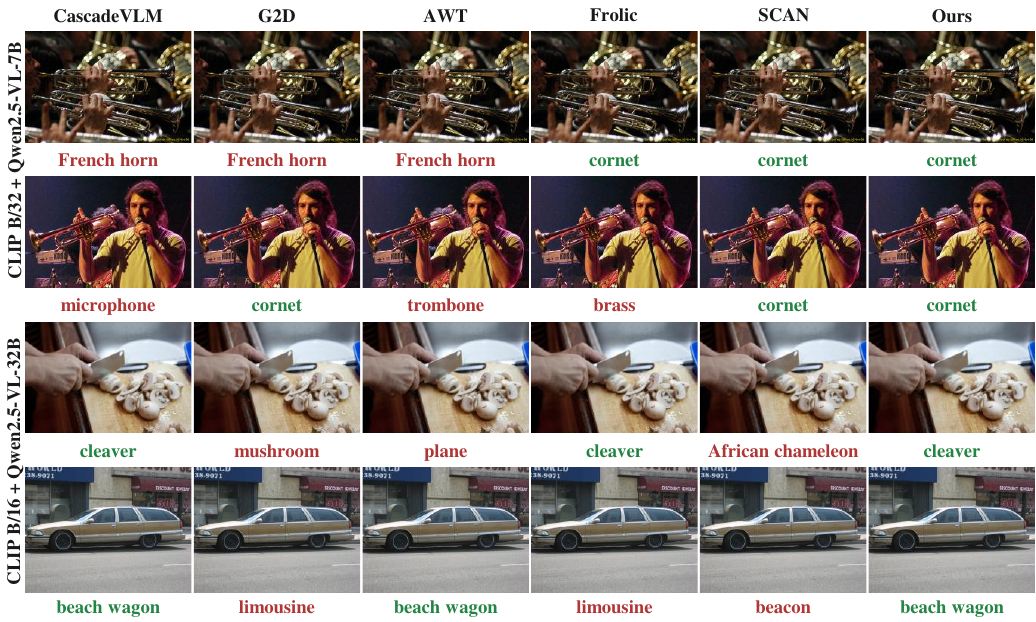}
  \caption{Qualitative comparison of CABLE with CascadeVLM, G2D,
  AWT, Frolic, and SCAN on ImageNet. The upper two rows use
  CLIP ViT-B/32 with Qwen2.5-VL-7B; the lower two use CLIP
  ViT-B/16 with Qwen2.5-VL-32B. SCAN retains its published
  fusion rule and uses the corresponding VLM for text matching
  in these examples; its original implementation uses
  Qwen3-Reranker-8B. Green marks correct predictions and red
  marks incorrect predictions.}
  \label{fig:qualitative}
\end{figure*}

We compare CABLE with existing zero-shot image recognition
methods, including AWT~\cite{zhu2024awt} and
Frolic~\cite{zhu2024frolic}. Figure~\ref{fig:qualitative} shows
the final predictions of six methods under the model settings
stated in the caption. In the first row, CascadeVLM and G2D
misclassify the cornet as French horn despite using a reduced
candidate set, showing that confusion between related classes
persists after candidate filtering. CABLE decomposes multiclass
selection into a sequence of YES/NO questions, asking in turn
whether the image belongs to each candidate class. The clearer
local decision boundaries of binary judgments help reduce
interference from comparing several related classes simultaneously.

Concept frequencies can differ substantially in public
image--text pretraining corpora. For example, the released
LAION-400M caption counts report 76,671 matches for mushroom
and 1,778 for cleaver, a ratio of over 43 to
1~\cite{udandarao2024no}. Frolic improves CLIP predictions
through prompt distribution learning and label bias
correction~\cite{zhu2024frolic}, but its classification still
relies on CLIP's existing image--text representations. When
these representations do not adequately encode the visual
details that distinguish classes, class-level bias correction
cannot supply the missing visual evidence. In the fourth row,
Frolic predicts limousine for the beach wagon image, whereas
CABLE correctly predicts beach wagon. CABLE uses the VLM to
inspect each candidate against the original image and adjusts
verification outputs relative to class baselines, allowing
candidates with different answer preferences to be compared
on a common scale. Finally, the calibrated results are combined
with CLIP matching information to determine the class, reducing
the influence of class-level bias.

\FloatBarrier
\subsection{Generalization Across Model Pairs}
\label{sec:model-transfer}

\begin{figure}[!htbp]
  \centering
  \includegraphics[width=\columnwidth]{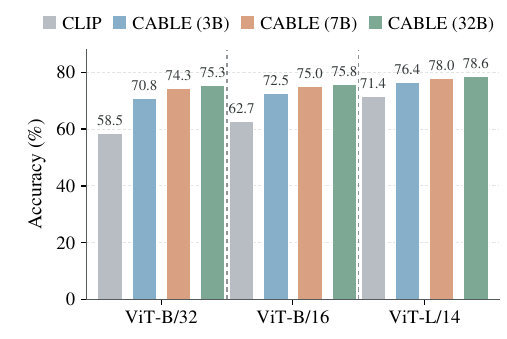}
  \caption{Mean classification accuracy across four recognition
  benchmarks using three CLIP encoders and three Qwen2.5-VL sizes.}
  \label{fig:model-transfer}
\end{figure}

To examine generalization across recognition tasks and model
combinations, we evaluate CABLE on four standard visual recognition
benchmarks: ImageNet, CUB, Cars, and UCF101. These datasets cover
general object classification, fine-grained bird and vehicle
recognition, and action recognition. We pair CLIP ViT-B/32,
ViT-B/16, and ViT-L/14 with Qwen2.5-VL-3B, 7B, and 32B,
forming nine model combinations. Figure~\ref{fig:model-transfer}
reports mean classification accuracy across the four datasets,
with equal weight assigned to each dataset. CABLE outperforms
the corresponding CLIP model in all nine combinations, and its
mean accuracy increases with VLM size.

\begin{samepage}
Because CABLE requires neither target-domain training nor labeled
calibration data, adapting it to a new model pair needs no retraining
or retuning: the class-wise coefficients are estimated from the
unlabeled cascade records produced by that run alone, and the same
procedure is applied to every pair. The consistent improvement in all
nine combinations therefore reflects a property of the decision rule
rather than pair-specific tuning. As the VLM grows from 3B to 32B,
the verification evidence becomes stronger, and CABLE's mean accuracy
rises accordingly.
We additionally evaluate CABLE with CLIP ViT-B/16 and
Qwen3-VL-8B~\cite{bai2025qwen3vl} to examine performance with
a different VLM family. These results are provided in
Appendix~\ref{sec:qwen3-transfer}.
\end{samepage}

\FloatBarrier
\subsection{Ablation Studies}
\label{sec:ablation}

\input{tables/table2}

We conduct ablation studies on the full test sets of ImageNet,
CUB, Cars, and UCF101. Table~\ref{tab:interface} reports the
unweighted mean accuracy for the two main model pairs, using
the same Top-20 candidate lists within each pair. We compare
CABLE with selecting the candidate with the highest VLM YES
probability, selecting the first candidate receiving a YES answer
from the VLM in CLIP order, and asking the VLM one multiclass
question over all candidates. The YES probability is normalized
over YES and NO. If every answer is NO, the first-YES control
returns the first CLIP candidate. Both binary controls reuse
the same verification sequences and omit calibration and final
CLIP fusion. CABLE
outperforms all three decision rules under both model pairs.

We next examine calibration while retaining the final CLIP
fusion. Combining the uncalibrated VLM verification log ratios
with CLIP log probabilities gives lower mean accuracy than
CABLE, showing the benefit of calibration under the same
fusion rule. Directly adding VLM YES probabilities to CLIP
matching probabilities also gives lower accuracy.
Removing final CLIP fusion also lowers mean accuracy in both
settings, supporting the use of calibrated verification together
with CLIP matching probabilities.

\FloatBarrier
\begin{samepage}
\subsection{Statistical Comparison}
\label{sec:statistical-comparison}

Table~\ref{tab:paired-imagenet} compares CABLE with the uncalibrated
binary predictions (Raw VLM), G2D, CascadeVLM, and SCAN on the same 50,000
ImageNet images. Two-sided exact McNemar tests with Holm
correction show significant differences in all eight comparisons
($p_{\mathrm H}<0.05$). Under both model pairs, CABLE corrects
more errors from each baseline than it introduces, supporting
the net classification gains observed in the main comparison.
\end{samepage}

\input{tables/table3}

%% file: tables/table1.tex
\begin{table*}[!tbp]
\centering
\caption{Accuracy (\%) on eight recognition benchmarks. Bold marks the highest accuracy within each model pair, and underline marks the second-highest. Avg. is the unweighted mean over the eight datasets. Direct VLM predicts from the complete vocabulary without CLIP retrieval.}
\label{tab:main}

\begingroup
\small
\setlength{\tabcolsep}{2.8pt}
\renewcommand{\arraystretch}{1.12}
\begin{tabularx}{\textwidth}{@{}cl*{9}{>{\centering\arraybackslash}X}@{}}
\toprule
& Method & CUB & Food101 & Pets & Cars & Dogs & SUN397 & ImageNet & UCF101 & Avg. \\
\midrule
\multirow{12}{*}{\rotatebox{90}{CLIP ViT-B/32 + Qwen2.5-VL-7B}} & CLIP (ICML'21)~\cite{radford2021learning} & 51.59 & 82.33 & 85.06 & 58.64 & 52.88 & 61.72 & 62.08 & 61.62 & 64.49 \\
 & Direct VLM & 38.37 & 83.20 & 87.41 & 62.13 & 63.85 & 61.71 & 54.25 & 73.17 & 65.51 \\
 & TPT (NeurIPS'22)~\cite{shu2022test} & 51.92 & 83.52 & 84.71 & 60.89 & 56.92 & 63.54 & 63.44 & 62.65 & 65.95 \\
 & DCLIP (ICLR'23)~\cite{menon2023visual} & 53.14 & 83.70 & 83.65 & 58.90 & 63.40 & 64.43 & 62.98 & 64.50 & 66.84 \\
 & TDA (CVPR'24)~\cite{karmanov2024efficient} & 54.18 & 84.45 & 87.41 & 59.91 & 59.87 & 65.58 & 64.47 & 66.06 & 67.74 \\
 & DMN-ZS (CVPR'24)~\cite{zhang2024dual} & 55.11 & 84.11 & 87.38 & 63.59 & 58.26 & 68.04 & 67.51 & 68.01 & 69.00 \\
 & CascadeVLM (EMNLP'24)~\cite{wei2024cascade} & 59.22 & 86.17 & 86.73 & \textbf{81.58} & 66.59 & 71.43 & 75.02 & \underline{76.32} & 75.38 \\
 & Frolic (NeurIPS'24)~\cite{zhu2024frolic} & 57.30 & 84.96 & 88.58 & 64.44 & 59.53 & 67.64 & 63.82 & 65.72 & 69.00 \\
 & BCA (CVPR'25)~\cite{zhou2025bayesian} & 53.78 & 83.87 & 86.92 & 61.32 & 56.70 & 66.31 & 64.67 & 63.60 & 67.15 \\
 & SCAN (AAAI'26)~\cite{yang2026endowing} & \underline{61.91} & 87.74 & 89.13 & \underline{79.75} & 68.34 & \underline{73.37} & \underline{75.14} & 74.62 & \underline{76.25} \\
 & G2D (ACM MM'26)~\cite{hao2026g2d} & 61.82 & \underline{87.82} & \underline{89.83} & 79.64 & \underline{68.47} & 72.50 & 74.59 & 72.88 & 75.95 \\
\cmidrule(l){2-11}
 & \textbf{CABLE (Ours)} & \textbf{63.36} & \textbf{89.07} & \textbf{89.92} & 79.34 & \textbf{69.38} & \textbf{75.09} & \textbf{76.88} & \textbf{77.61} & \textbf{77.58} \\
\midrule
\multirow{12}{*}{\rotatebox{90}{CLIP ViT-B/16 + Qwen2.5-VL-32B}} & CLIP (ICML'21)~\cite{radford2021learning} & 55.07 & 88.29 & 88.23 & 63.72 & 60.49 & 62.95 & 66.73 & 65.27 & 68.84 \\
 & Direct VLM & 45.13 & 78.59 & 86.35 & 72.99 & 59.46 & 66.67 & 68.04 & 69.34 & 68.32 \\
 & TPT (NeurIPS'22)~\cite{shu2022test} & 57.47 & 89.13 & 87.16 & 65.20 & 62.35 & 65.76 & 68.92 & 68.28 & 70.54 \\
 & DCLIP (ICLR'23)~\cite{menon2023visual} & 57.63 & 88.49 & 86.89 & 62.90 & 70.08 & 66.94 & 68.09 & 68.57 & 71.20 \\
 & TDA (CVPR'24)~\cite{karmanov2024efficient} & 57.44 & 88.83 & 89.64 & 64.66 & 65.96 & 67.85 & 69.40 & 70.45 & 71.78 \\
 & DMN-ZS (CVPR'24)~\cite{zhang2024dual} & 59.27 & 88.88 & 91.99 & 67.98 & 63.89 & 70.41 & 72.28 & 72.27 & 73.37 \\
 & CascadeVLM (EMNLP'24)~\cite{wei2024cascade} & \underline{67.02} & 86.59 & 88.63 & \underline{81.06} & 68.89 & 70.46 & 76.10 & \underline{73.54} & 76.54 \\
 & Frolic (NeurIPS'24)~\cite{zhu2024frolic} & 63.19 & \underline{90.15} & \underline{92.31} & 69.32 & 66.43 & 69.95 & 69.11 & 69.20 & 73.71 \\
 & BCA (CVPR'25)~\cite{zhou2025bayesian} & 57.47 & 89.14 & 90.43 & 66.42 & 62.76 & 68.58 & 69.75 & 67.51 & 71.51 \\
 & SCAN (AAAI'26)~\cite{yang2026endowing} & 66.71 & 89.46 & 89.89 & 79.22 & \textbf{71.99} & \underline{73.08} & \underline{76.83} & 73.35 & \underline{77.57} \\
 & G2D (ACM MM'26)~\cite{hao2026g2d} & 64.88 & \textbf{90.44} & 90.92 & 78.03 & 70.06 & 70.99 & 74.84 & 72.38 & 76.57 \\
\cmidrule(l){2-11}
 & \textbf{CABLE (Ours)} & \textbf{68.14} & 89.18 & \textbf{92.42} & \textbf{81.28} & \underline{71.42} & \textbf{74.35} & \textbf{78.32} & \textbf{75.31} & \textbf{78.80} \\
\bottomrule
\end{tabularx}
\endgroup

\end{table*}

%% file: tables/table2.tex
\begin{table}[!htbp]
\centering
\caption{Mean accuracy (\%) on ImageNet, CUB, Cars, and UCF101.
$\Delta$ is the accuracy difference from CABLE.}
\label{tab:interface}
\small
\setlength{\tabcolsep}{2.1pt}
\renewcommand{\arraystretch}{1.08}
\begin{tabularx}{\columnwidth}{Xrrrr}
\toprule
& \multicolumn{2}{c}{B/32 + 7B} & \multicolumn{2}{c}{B/16 + 32B} \\
\cmidrule(lr){2-3}\cmidrule(l){4-5}
Configuration & Acc. $\uparrow$ & $\Delta$ & Acc. $\uparrow$ & $\Delta$ \\
\midrule
Zero-shot CLIP & 58.48 & --- & 62.70 & --- \\
\midrule
\multicolumn{5}{l}{\textit{Cascaded Binary Verification (\S\ref{sec:verification})}} \\
\addlinespace[2pt]
Highest VLM YES probability & 72.92 & $-1.38$ & 74.24 & $-1.52$ \\
First VLM YES in CLIP order & 71.50 & $-2.80$ & 74.17 & $-1.59$ \\
Single multiclass question & 73.26 & $-1.04$ & 73.95 & $-1.81$ \\
\midrule
\multicolumn{5}{l}{\textit{Class-wise Binary Calibration (\S\ref{sec:calibration})}} \\
\addlinespace[2pt]
Uncalibrated VLM scores + CLIP & 73.16 & $-1.13$ & 75.51 & $-0.25$ \\
YES probabilities added to CLIP probabilities & 72.67 & $-1.62$ & 75.16 & $-0.60$ \\
Without final CLIP fusion & 73.96 & $-0.34$ & 74.98 & $-0.78$ \\
\midrule
\textbf{CABLE} & \textbf{74.30} & --- & \textbf{75.76} & --- \\
\bottomrule
\end{tabularx}
\end{table}

%% file: tables/table3.tex
\begin{table}[!htbp]
\centering
\caption{Paired ImageNet significance tests using 50,000 images
per model pair. Entries are two-sided exact McNemar $p$ values
with Holm correction over all eight comparisons.}
\label{tab:paired-imagenet}
\small
\setlength{\tabcolsep}{0.8pt}
\renewcommand{\arraystretch}{1.10}
\begin{tabular*}{\columnwidth}{@{\extracolsep{\fill}}lcccc@{}}
\toprule
CABLE vs. & Raw VLM & G2D & CascadeVLM & SCAN \\
\midrule
\multicolumn{5}{@{}l}{\textit{CLIP ViT-B/32 + Qwen2.5-VL-7B}} \\
$p_{\mathrm H}$ & $9.5\!\times\!10^{-36}$ & $4.3\!\times\!10^{-65}$ & $4.7\!\times\!10^{-36}$ & $2.0\!\times\!10^{-37}$ \\
\midrule
\multicolumn{5}{@{}l}{\textit{CLIP ViT-B/16 + Qwen2.5-VL-32B}} \\
$p_{\mathrm H}$ & $2.4\!\times\!10^{-59}$ & $1.7\!\times\!10^{-148}$ & $1.8\!\times\!10^{-55}$ & $5.0\!\times\!10^{-30}$ \\
\bottomrule
\end{tabular*}

\end{table}

%% file: sec/5_conclusion.tex
\FloatBarrier
\section{Conclusion}
\label{sec:conclusion}

We introduced CABLE, a zero-shot image classification framework
based on calibrated cascaded binary verification without additional
model training.
To address the difficulty of choosing the correct class from
a large label space, the framework uses cascaded binary
verification to decompose multiclass selection into individual
judgments and reduce interference between related classes.
To compare YES/NO judgments from different class questions,
CABLE uses the original VLM winner from each complete
candidate list as an unlabeled reference for class-wise
probability calibration. The calibrated contributions are combined
with CLIP matching information. Compared with the existing zero-shot
methods, CABLE achieves higher mean classification accuracy
and shows generalization across visual domains, image encoders,
and VLM sizes.

%% file: sec/llm_usage.tex
\section*{LLM Usage Statement}
OpenAI ChatGPT and Codex were used to polish the authors' writing
on related work and experiments. Codex was also used for literature
searches and citation checks, code generation and debugging, data
preparation, figure preparation, and experiment execution and analysis. The authors
reviewed the outputs and remain responsible for the submitted work.
Within CABLE, Qwen2.5-VL and Qwen3-VL are used for candidate verification.

%% file: sec/appendix.tex
\appendix
\section*{Supplementary Material}

\section{Prompt Templates}
\label{sec:prompt-templates}

Figure~\ref{fig:prompt-templates} shows the general prompts used
for candidate verification. The placeholder \texttt{\{nm\}} denotes
the current class, and \texttt{\{candidate\_list\}} lists the
Top-20 classes in descending CLIP order, one class per line.
The first question follows the input prefix shown in the figure.

\begin{figure}[!ht]
\centering
\begingroup
\setlength{\fboxsep}{6pt}
\fbox{\begin{minipage}[t]{\dimexpr\columnwidth-2\fboxsep-2\fboxrule\relax}
\small\textbf{First question}
\medskip

\footnotesize\ttfamily\raggedright
Query image:\par
<IMAGE>\par
Candidate categories:\par
\{candidate\_list\}\par\medskip
Among these candidate categories, is \{nm\} the single most accurate category for the query image? Answer YES or NO.
\end{minipage}}
\par\smallskip
\fbox{\begin{minipage}[t]{\dimexpr\columnwidth-2\fboxsep-2\fboxrule\relax}
\small\textbf{Subsequent questions}
\medskip

\footnotesize\ttfamily\raggedright
Among the candidate categories listed above, is \{nm\} the single most accurate category for the SAME query image? Answer YES or NO.
\end{minipage}}
\endgroup
\caption{Prompt templates for cascaded binary verification.
\texttt{<IMAGE>} denotes the original query image.}
\label{fig:prompt-templates}
\end{figure}

Visually similar classes often share attributes, so the same visual cue
may support several candidates. Independent verification assesses
whether each candidate matches the image, while the final prediction
requires choosing one class. We therefore verify all candidates in a
single dialogue and retain each question and answer so that later
judgments can draw on earlier judgments about the same image.
We query candidates in descending order of CLIP matching probability,
making the answers for the strongest initial matches available to later
rounds. Once verification is complete, we adjust the results relative to
each class's baseline selection tendency and combine them with CLIP
matching information to make the final prediction.

After each question, we obtain the YES and NO probabilities
and compute the verification log ratio $s_{i,c}$ using Eq.~\ref{eq:score}.
We append \texttt{Yes} when $s_{i,c}>0$ and \texttt{No}
otherwise. The next question uses the original image and the
preceding question--answer pairs as context.
\FloatBarrier

\section{Derivation of the Probability Mapping}
\label{sec:sigmoid-derivation}

Let $\mathcal{C}_i$ be the candidate list retained by CLIP for
image $i$, and let $\mathcal{D}_c=\{i:c\in\mathcal{C}_i\}$.
The verification log ratio is $s_{i,c}=\log(\pi^+_{i,c}/\pi^-_{i,c})$,
using the summed YES and NO token probabilities at the first
answer position. Set $R_{i,c}=1$ if $c$ has the largest original
verification log ratio in $\mathcal{C}_i$ and $0$ otherwise.
CLIP order breaks ties, giving one selected class per image
without using the true label. Let $N_c=|\mathcal{D}_c|$ count the images whose candidate lists include class $c$, and let $K_c=\sum_{i\in\mathcal{D}_c}R_{i,c}$ count those in which $c$ is selected.

At verification log ratio $s$, $q_c(s)$ is the probability that $c$
is the original VLM's first choice among the candidates.
Matching the selection frequency and its first-order association
with $s$ gives the unpenalized moment constraints
\begin{equation}
\label{eq:moments}
\begin{aligned}
\sum_{i\in\mathcal{D}_c}q_c(s_{i,c})&=K_c,\\
\sum_{i\in\mathcal{D}_c}s_{i,c}q_c(s_{i,c})
&=\sum_{i\in\mathcal{D}_c}s_{i,c}R_{i,c}.
\end{aligned}
\end{equation}
Index the $N_c$ class records by $i=1,\ldots,N_c$, and write
$s_i$, $r_i$, and $q_i$ for their verification log ratios, selection
indicators, and selection probabilities. Following conditional
maximum-entropy modeling~\cite{berger1996maximum}, we maximize
\begin{equation}
\begin{aligned}
&\max_{0\leq q_i\leq1}\ \sum_{i=1}^{N_c}h(q_i),\\
&h(q)=-q\log q-(1-q)\log(1-q),
\end{aligned}
\end{equation}
subject to Eq.~\ref{eq:moments}, with Lagrange multipliers $A$ and $B$.
\begin{equation}
\begin{aligned}
\mathcal L&=\sum_i h(q_i)+A\sum_i(q_i-r_i)\\
&\quad+B\sum_i s_i(q_i-r_i).
\end{aligned}
\end{equation}
For an interior solution,
\begin{gather}
\frac{\partial\mathcal L}{\partial q_i}
=\log\frac{1-q_i}{q_i}+A+Bs_i=0,
\\
q_i=\frac{1}{1+\exp[-(A+Bs_i)]}.
\end{gather}
Consequently, the selection log odds are affine in the score:
\begin{equation}
\label{eq:selection-logit}
\log\frac{q_c(s)}{1-q_c(s)}=A_c+B_cs.
\end{equation}
Here $A_c$ and $B_c$ are the intercept and slope for class $c$.
The two moment constraints lead to the sigmoid mapping in
Eq.~\ref{eq:selection-logit}. When a finite solution exists, the
constrained maximum-entropy solution agrees with the maximum-likelihood
fit of the logistic model~\cite{berger1996maximum}. For a class that is
never selected, the unpenalized fit reaches zero selection probability
only in the limit. Appendix~\ref{sec:firth-baseline} describes how we
obtain finite coefficient estimates in this case.
\section{Class-wise Binary Calibration}
\label{sec:firth-baseline}

\subsection{Fitting the Selection Probability}

For the class records in $\mathcal{D}_c$, write
$q_{i,c}=q_c(s_{i,c})$ and
$\phi_{i,c}=(1,s_{i,c})^{\top}$. The Bernoulli log likelihood
and Fisher information matrix used in Eq.~\ref{eq:firth} are
\begin{equation}
\label{eq:likelihood}
\begin{aligned}
\ell_c
&=\sum_{i\in\mathcal{D}_c}R_{i,c}\log q_{i,c}\\
&\quad+\sum_{i\in\mathcal{D}_c}(1-R_{i,c})\log(1-q_{i,c}),\\
I_c
&=\sum_{i\in\mathcal{D}_c}q_{i,c}(1-q_{i,c})
\phi_{i,c}\phi_{i,c}^{\top}.
\end{aligned}
\end{equation}
The Firth criterion adds $\tfrac12\log\det I_c$ to
$\ell_c$~\cite{firth1993bias}. For full-rank designs, we fit both
coefficients without sign constraints and denote the estimates by
$\widehat A_c$ and $\widehat B_c$.

A class may enter the candidate lists without ever becoming the
original VLM first choice, giving $K_c=0$. This occurs for two
CUB classes under each main model pair. If the verification
values vary, the design remains full rank, but ordinary maximum
likelihood has no finite maximizer: setting $B_c=0$ and taking
$A_c\to-\infty$ drives all fitted selection probabilities to zero.
The Fisher information then degenerates, so
$\tfrac12\log\det I_c\to-\infty$. The Firth criterion instead
admits finite coefficient estimates~\cite{kosmidis2021jeffreys}.
The all-selected case $K_c=N_c$ is analogous.

\subsection{Class Baseline and Final Classification}

Equation~\ref{eq:increment} compares the fitted and baseline
selection log odds, with $q_{0,c}$ denoting the class baseline
probability. The curve varies with the verification log ratio.
The baseline fixes the slope at zero to capture the class's
usual selection tendency. Both fits retain the same records,
verification log ratios, and two-parameter information penalty.

Let $\Phi_c$ have rows
$(1,s_{i,c})$. At a constant probability $q$, we have
$I_c=q(1-q)\Phi_c^{\top}\Phi_c$. For a full-rank design,
\begin{gather}
\label{eq:reference-determinant}
\det I_c=[q(1-q)]^2\det(\Phi_c^{\top}\Phi_c),
\\
\label{eq:reference-penalty}
\tfrac12\log\det I_c
=\log q+\log(1-q)+\mathrm{const}.
\end{gather}
Combining this penalty with the $K_c$ selected and
$N_c-K_c$ unselected records gives the objective below
up to a constant independent of $q$.
\begin{equation}
\label{eq:reference-objective}
J_{0,c}(q)=(K_c+1)\log q+(N_c-K_c+1)\log(1-q).
\end{equation}
The retained
penalty contributes one effective count to each outcome
under the retained two-parameter criterion~\cite{firth1993bias,kosmidis2021jeffreys}.
Differentiation gives
\begin{equation}
\label{eq:reference-stationarity}
\frac{K_c+1}{q}-\frac{N_c-K_c+1}{1-q}=0,
\end{equation}
whose solution is $q_{0,c}=(K_c+1)/(N_c+2)$.

Substituting Eq.~\ref{eq:selection-logit} into
Eq.~\ref{eq:increment} gives the evaluated form
\begin{equation}
\label{eq:increment-expanded}
e_{i,c}=\widehat A_c+\widehat B_cs_{i,c}
-\log\frac{q_{0,c}}{1-q_{0,c}}.
\end{equation}
The factor $\exp(e_{i,c})$ is the ratio of the fitted selection
odds to the class baseline selection odds. With $p_{i,c}$
denoting the full-vocabulary CLIP matching probability, the
final prediction is
\[
\widehat y_i=\arg\max_{c\in\mathcal{C}_i}
\left[\log p_{i,c}+e_{i,c}\right].
\]

\section{Experimental Details}
\label{sec:experimental-details}

\subsection{Computational Cost}
\label{sec:cost}

Table~\ref{tab:cost} reports parameter counts, FLOPs per
image, inference time, and accuracy on ImageNet. Times are from the
full 50,000-image validation runs, and accuracies are from the main
comparison. The verification setup in Sec.~\ref{sec:implementation}
and the separate CLIP timing both use four NVIDIA GeForce RTX~4090~D GPUs.
We time CABLE, CascadeVLM, and G2D from the first to the last saved
inference record, and Direct VLM and SCAN from the first request to
the final response, including SCAN's reranking stage.

{\nolinenumbers\begin{minipage}{\columnwidth}\input{tables/table4}\end{minipage}}
\medskip

SCAN generates a long description for each image, one token at a time.
Because CABLE only reads the YES and NO probabilities at the first
answer position for each candidate, it takes less inference time than
SCAN in both settings.

\begin{table*}[!t]
{\nolinenumbers\input{tables/table6}}
\bigskip
{  \centering
  \includegraphics[width=\textwidth,pagebox=cropbox,trim={7.5bp 9bp 7.5bp 8bp},clip]{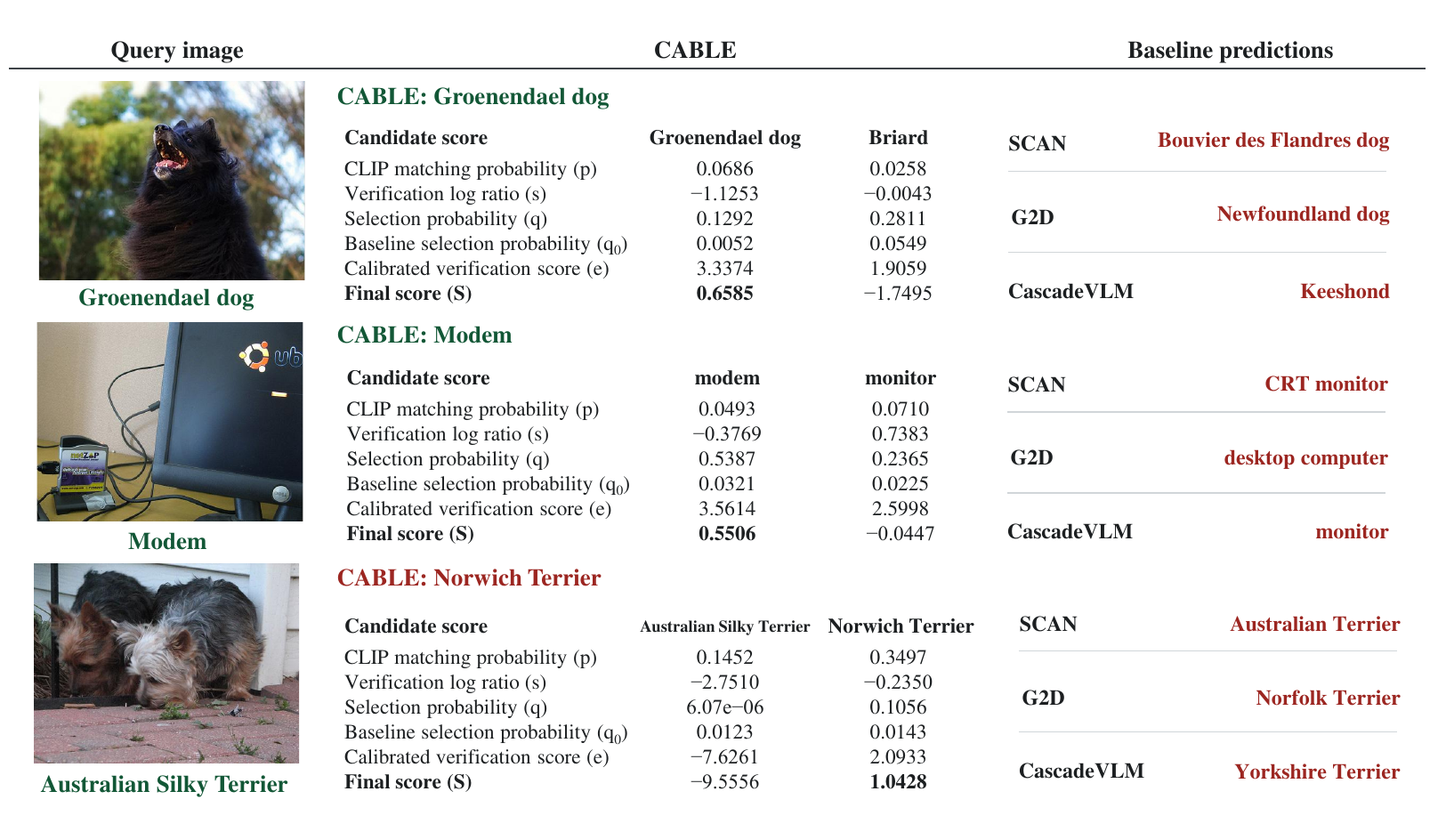}
  \captionof{figure}{ImageNet case studies with CLIP ViT-B/32 and Qwen2.5-VL-7B.
  From top to bottom, the ground-truth classes are Groenendael dog, modem, and Australian Silky Terrier.}
  \label{fig:imagenet-cases}
\par}
\end{table*}

\subsection{Experimental Setup}
\label{sec:baseline-setup}

CABLE follows SCAN~\cite{yang2026endowing} in CLIP image preprocessing
and uses the same budget of 20 candidate classes. Section~\ref{sec:implementation}
gives the CLIP class text template, and Fig.~\ref{fig:prompt-templates} shows
the CABLE verification questions. For ViT-B/16, we use the SCAN results
on CUB, Food101, Pets, Cars, Dogs, and SUN397 from the paper and
the authors' public release~\cite{yang2026endowing}. We evaluate SCAN
on the remaining model and dataset combinations in Table~\ref{tab:main}.

For the other baselines, we follow the released implementations. TPT, DCLIP,
TDA, DMN-ZS, Frolic, and BCA follow their published procedures, with dynamic
memory for DMN-ZS and InMaP and CuPL inputs for Frolic. CascadeVLM uses
prediction entropy to decide whether to query the VLM and retains the CLIP
prediction for the other images~\cite{wei2024cascade}. G2D uses its adaptive
candidate selection to provide three to ten candidate classes to the
VLM~\cite{hao2026g2d}.

\subsection{Class Names and Answer Parsing}
\label{sec:class-names-and-parsing}

We evaluate predictions using the class IDs of each dataset. CABLE
selects a class ID directly from its candidate list. For Direct VLM,
we normalize the generated text and match complete class names from
the dataset vocabulary. For the ImageNet answer \emph{Border Collie},
the match for \emph{collie} is contained within the longer match
and is discarded. An answer counts as incorrect unless exactly one
class remains.

\subsection{Dataset Splits}
\label{sec:shared-inputs}

We use the official test splits for CUB, Pets, Cars, Food101, and
Dogs, the fixed evaluation list for SUN397, the test split from Zhou
et al.~\cite{zhou2022learning} for UCF101, and the full ImageNet
validation set. Within each dataset, all methods use the same
images and class IDs.
Table~\ref{tab:dataset-statistics} lists the number of classes and
test images for each dataset.

\subsection{Case Studies}
\label{sec:imagenet-case-studies}

The first image in Fig.~\ref{fig:imagenet-cases} shows why
a reduced candidate set can still be ambiguous. The dark,
shaggy coat is shared by several breeds, whereas the pointed
ears and head shape are more informative for identifying
\emph{Groenendael dog}. The raw VLM response favors
\emph{Briard}. After adjustment relative to each class baseline,
Groenendael dog has the higher calibrated verification score.
Combining that score with the CLIP match puts Groenendael
dog first.

In the second image, the monitor dominates the frame, and the
modem is the small device on the left. The raw VLM responses
favor the monitor. Querying the modem separately gives it its
own verification result. That result is stronger relative to
the modem's usual selection tendency than the monitor's is
relative to its own. This difference offsets the modem's
weaker CLIP match and leads CABLE to select it.

In the last image, the two small dogs have similar long coats,
and their faces are partly obscured. The labeled \emph{Australian
Silky Terrier} remains in the candidate set, but its verification
result falls below its class baseline. Both CLIP and the raw
VLM response favor \emph{Norwich Terrier}, which remains first
after calibration. All four methods predict different terriers.
When the image offers little evidence to distinguish the breeds,
adjusting class preferences alone cannot recover the label.

\begin{table*}[!t]
{\nolinenumbers\input{tables/table11}}
\medskip
{\nolinenumbers\input{tables/table14}}
\medskip
{\nolinenumbers\input{tables/table12}}
\end{table*}

\subsection{Model Comparison on All Eight Datasets}
\label{sec:model-transfer-details}

Table~\ref{tab:model-transfer} extends the four-benchmark comparison in
Fig.~\ref{fig:model-transfer} of the main paper to all eight datasets in
Table~\ref{tab:main}. Across these eight datasets, CABLE improves mean
accuracy over the corresponding CLIP baseline for all nine model pairs.
These results highlight a common problem in how VLMs verify candidate classes
\cite{reif2024beyond,atabuzzaman2025benchmarking}. The YES probability
reflects evidence in the input and may also reflect a preference for
a class. CABLE uses class baselines from the complete cascade to adjust
verification scores.

Future work could examine whether CABLE's calibration approach can improve
decisions in other tasks that start with the top~$K$ candidates. In question
answering, a language model could assess whether each retrieved passage
contains evidence for an answer~\cite{nogueira2020documentranking}. In
document classification, it could verify whether each candidate label
describes the document's main topic~\cite{gupta2026confusion}. When the
same labels recur across documents, unlabeled verification records could
be used to estimate how often the model favors each label and test whether
adjusting for these tendencies improves the final classification.

\subsection{Candidate Budget}
\label{sec:candidate-budget}

Table~\ref{tab:candidate-budget} reports mean accuracy across the eight
datasets in Table~\ref{tab:main}, weighting each dataset equally. For CABLE,
we refit the calibration on the first $K$ rounds of the recorded cascades.
CascadeVLM~\cite{wei2024cascade} and SCAN~\cite{yang2026endowing} select a
class from CLIP's top $K$ candidates. G2D~\cite{hao2026g2d} receives $K$
candidate suggestions and retains its original routing and decoding.
At $K=20$, CABLE, CascadeVLM, and SCAN use the main comparison results.

\begin{samepage}
As $K$ increases, lower-ranked candidates enter the comparison, including
correct classes outside the top five. CABLE's mean accuracy increases with
$K$ in both settings and is highest at $K=5$, $10$, $15$, and $20$.
\end{samepage}

\subsection{Generalization to Qwen3-VL}
\label{sec:qwen3-transfer}

Table~\ref{tab:qwen3-transfer} compares CABLE and
SCAN~\cite{yang2026endowing} with ViT-B/16, Qwen3-VL-8B, and
20 candidates. SCAN retains its dedicated reranker. CABLE improves
zero-shot image classification accuracy on all eight datasets,
showing that its gains extend to a recent VLM.

%% file: tables/table4.tex
\par\begingroup
\centering
\captionof{table}{ImageNet inference cost and accuracy.}
\label{tab:cost}
\footnotesize
\setlength{\tabcolsep}{2pt}
\renewcommand{\arraystretch}{0.90}
\begin{tabularx}{\columnwidth}{@{}l*{4}{>{\centering\arraybackslash}X}@{}}
\toprule
Method & \shortstack{Params.\\(B)} & \shortstack{FLOPs\\(T/img)} & \shortstack{Elapsed\\(min)} & \shortstack{Acc.\\(\%)$\uparrow$} \\
\midrule
\multicolumn{5}{@{}l}{\textit{CLIP ViT-B/32 + Qwen2.5-VL-7B}} \\
CLIP & 0.151 & 0.009 & 1.21 & 62.08 \\
Direct VLM & 8.292 & 73.424 & 250.10 & 54.25 \\
CascadeVLM & 8.443 & 6.087 & 174.47 & 75.02 \\
SCAN & 16.632 & 163.114 & 772.13 & 75.14 \\
G2D & 8.443 & 33.9 & 52.05 & 74.59 \\
\textbf{CABLE} & 8.443 & 253.842 & 749.16 & \textbf{76.88} \\
\midrule
\multicolumn{5}{@{}l}{\textit{CLIP ViT-B/16 + Qwen2.5-VL-32B}} \\
CLIP & 0.150 & 0.035 & 1.18 & 66.73 \\
Direct VLM & 34.142 & 330.962 & 3{,}828.24 & 68.04 \\
CascadeVLM & 34.291 & 24.181 & 158.26 & 76.10 \\
SCAN & 42.480 & 276.795 & 2{,}977.37 & 76.83 \\
G2D & 34.291 & 136.1 & 1{,}149.98 & 74.84 \\
\textbf{CABLE} & 34.291 & 1080.679 & 963.36 & \textbf{78.32} \\
\bottomrule
\end{tabularx}
\par\endgroup

%% file: tables/table6.tex
\par\begingroup
\centering
\caption{Evaluation sets used in the main comparison.}
\label{tab:dataset-statistics}
\footnotesize
\begin{tabularx}{\linewidth}{@{}l*{8}{>{\centering\arraybackslash}X}@{}}
\toprule
Dataset & CUB & Food101 & Pets & Cars & Dogs & SUN397 & ImageNet & UCF101 \\
\midrule
Classes & 200 & 101 & 37 & 196 & 120 & 397 & 1,000 & 101 \\
Images & 5,794 & 25,250 & 3,669 & 8,041 & 8,580 & 19,850 & 50,000 & 3,783 \\
\bottomrule
\end{tabularx}
\par\endgroup

%% file: tables/table11.tex
\par\begingroup
\centering
\captionof{table}{Accuracy (\%) across eight recognition benchmarks and nine model pairs. VLM sizes refer to Qwen2.5-VL.}
\label{tab:model-transfer}
\footnotesize
\setlength{\tabcolsep}{2.5pt}
\renewcommand{\arraystretch}{0.92}
\begin{tabularx}{\linewidth}{@{}l*{12}{>{\centering\arraybackslash}X}@{}}
\toprule
 & \multicolumn{4}{c}{ViT-B/32}
 & \multicolumn{4}{c}{ViT-B/16}
 & \multicolumn{4}{c}{ViT-L/14} \\
\cmidrule(lr){2-5}\cmidrule(lr){6-9}\cmidrule(l){10-13}
Dataset & CLIP & 3B & 7B & 32B & CLIP & 3B & 7B & 32B & CLIP & 3B & 7B & 32B \\
\midrule
CUB & 51.59 & 61.43 & 63.36 & 68.07 & 55.07 & 63.26 & 64.53 & 68.14 & 62.13 & 66.79 & 66.59 & 70.45 \\
Food101 & 82.33 & 86.41 & 89.07 & 87.91 & 88.29 & 87.99 & 90.16 & 89.18 & 92.57 & 90.17 & 92.10 & 90.83 \\
Pets & 85.06 & 88.09 & 89.92 & 91.09 & 88.23 & 89.40 & 91.41 & 92.42 & 93.10 & 92.40 & 93.57 & 93.73 \\
Cars & 58.64 & 74.90 & 79.34 & 80.81 & 63.72 & 76.76 & 78.93 & 81.28 & 76.42 & 82.00 & 83.50 & 83.82 \\
Dogs & 52.88 & 67.06 & 69.38 & 69.55 & 60.49 & 69.24 & 71.45 & 71.42 & 68.18 & 72.32 & 74.93 & 74.84 \\
SUN397 & 61.72 & 72.08 & 75.09 & 74.29 & 62.95 & 72.08 & 75.24 & 74.35 & 66.63 & 73.85 & 76.14 & 75.69 \\
ImageNet & 62.08 & 74.97 & 76.88 & 77.16 & 66.73 & 76.41 & 78.20 & 78.32 & 73.45 & 78.74 & 79.82 & 80.02 \\
UCF101 & 61.62 & 71.90 & 77.61 & 75.05 & 65.27 & 73.38 & 78.19 & 75.31 & 73.78 & 78.06 & 82.00 & 80.17 \\
\midrule
Avg. & 64.49 & 74.61 & 77.58 & 77.99 & 68.84 & 76.06 & 78.52 & 78.80 & 75.78 & 79.29 & 81.08 & 81.20 \\
\bottomrule
\end{tabularx}
\par\endgroup

%% file: tables/table14.tex
\par\begingroup
\centering
\captionof{table}{Mean accuracy (\%) on eight datasets at different candidate budgets.}
\label{tab:candidate-budget}
\footnotesize
\renewcommand{\arraystretch}{0.92}
\setlength{\tabcolsep}{5pt}
\begin{tabularx}{\linewidth}{@{}c*{8}{>{\centering\arraybackslash}X}@{}}
\toprule
 & \multicolumn{4}{c}{ViT-B/32 + Qwen2.5-VL-7B}
 & \multicolumn{4}{c}{ViT-B/16 + Qwen2.5-VL-32B} \\
\cmidrule(lr){2-5}\cmidrule(l){6-9}
\textit{K} & G2D & SCAN & CascadeVLM & CABLE & G2D & SCAN & CascadeVLM & CABLE \\
\midrule
5 & 75.82 & 75.07 & 74.48 & \textbf{75.91} & 76.51 & 76.93 & 76.34 & \textbf{77.60} \\
10 & 75.95 & 76.07 & 74.95 & \textbf{77.03} & 76.68 & 77.33 & 76.46 & \textbf{78.38} \\
15 & 75.99 & 76.32 & 75.21 & \textbf{77.37} & 76.74 & 77.38 & 76.56 & \textbf{78.75} \\
20 & 76.09 & 76.25 & 75.38 & \textbf{77.58} & 76.77 & 77.57 & 76.54 & \textbf{78.80} \\
\bottomrule
\end{tabularx}
\par\endgroup

%% file: tables/table12.tex
\par\begingroup
\centering
\captionof{table}{Accuracy (\%) with ViT-B/16 and Qwen3-VL-8B.}
\label{tab:qwen3-transfer}
\small
\renewcommand{\arraystretch}{1.02}
\setlength{\tabcolsep}{4pt}
\begin{tabularx}{\linewidth}{@{}l*{9}{>{\centering\arraybackslash}X}@{}}
\toprule
Method & CUB & Food101 & Pets & Cars & Dogs & SUN397 & ImageNet & UCF101 & Avg. \\
\midrule
SCAN & 57.71 & 90.86 & 89.70 & 76.82 & 65.71 & 72.99 & 76.35 & 78.14 & 76.03 \\
CABLE & \textbf{61.79} & \textbf{91.41} & \textbf{91.69} & \textbf{80.71} & \textbf{68.07} & \textbf{73.73} & \textbf{77.87} & \textbf{78.75} & \textbf{78.00} \\
\bottomrule
\end{tabularx}
\par\endgroup